\documentclass[conference]{IEEEtran}
\IEEEoverridecommandlockouts
\pdfoutput=1
\usepackage{cite}
\usepackage{amsmath,amssymb,amsfonts}
\usepackage{algorithmic}
\usepackage{graphicx}
\usepackage{textcomp}
\usepackage{xcolor}
\def\BibTeX{{\rm B\kern-.05em{\sc i\kern-.025em b}\kern-.08em
    T\kern-.1667em\lower.7ex\hbox{E}\kern-.125emX}}
\begin{document}

\title{Simulator-Based Machine Learning for\\ Picking Up and Manipulating Tangled Wires\\
}

\author{\IEEEauthorblockN{1\textsuperscript{st} Masataka Goto}
\IEEEauthorblockA{\textit{Integral Japan} \\
Tokyo, Japan \\
masa.shiraoka904@gmail.com}
\and
\IEEEauthorblockN{2\textsuperscript{nd} Thanisorn Oon pitipongsa}
\IEEEauthorblockA{\textit{Integral Japan} \\
Tokyo, Japan \\
thanisorn.2543@gmail.com}
\and
\IEEEauthorblockN{3\textsuperscript{rd} Nima Asgharbeygi}
\IEEEauthorblockA{\textit{Integral AI} \\
Mountain View, USA \\
nima@integral.ai}\\
\and
\IEEEauthorblockN{4\textsuperscript{th} Jad Tarifi}
\IEEEauthorblockA{\textit{Integral AI} \\
Mountain View, USA \\
jad@integral.ai}\\
}

\maketitle

\begin{abstract}
We developed a wire handling robotic system capable of efficiently picking an untangled wire from a pile of tangled wires using a machine learning model trained on a dataset generated by a simulator. By utilizing a gripper with two distinct types of fingers and coordinating the actions of two robots, our system successfully performed a sequence of complex tasks, including picking up wires, inserting them into plugs, and hanging them on hooks. This approach demonstrates the potential for automating wire handling tasks, which are critical in various industrial applications.
\end{abstract}

\begin{IEEEkeywords}
Grasping, Deformable Linear Objects, Robotic Manipulation, Factory Automation
\end{IEEEkeywords}

\section{Introduction}
Manipulating deformable linear objects, such as wires, ropes, or cables, remains a challenging task in the field of robotics. 
These objects exhibit complex behaviors like bending, twisting, and entangling, making their manipulation highly unpredictable and difficult to model accurately. 
Various attempts have been made to tackle the challenges associated with manipulating deformable linear objects, with research exploring different approaches, including the use of robotic arms, vision systems, and machine learning techniques \cite{b1, b2, b3}.
In recent years, the demand for wire harness assembly has been increasing especially in the industrial sector.
Wire harnesses, which are essential components in automotive, aerospace, and electronics industries, require precise handling and assembly due to their complex structure and the need for reliable connections. 
The task of extracting a single wire from a tangled mass of wires is particularly difficult and time-consuming, often requiring manual intervention.
To address these challenges, Zhang et al. introduced a method that utilizes depth image recognition combined with effective motion strategies to pick up entangled wires \cite{b4}. While this approach demonstrates the potential of robotic systems to handle tangled wires, it is limited to the initial task of wire extraction and does not address the entire sequence of operations required for assembly, such as routing the wires and connecting them to designated points.

In this paper, we propose the development of a robot system that not only picks up untangled wires based on machine learning algorithms, but also completes the entire process from picking to routing.

\section{Machine Learning for Grasping}
We use machine learning models to find the position and posture of the best grasping point. A simulator is used to generate the training dataset. To grasp a wire, it is necessary to know not only the position of the grasping point but also the two-dimensional posture of the wire. Separating the models for position and pose facilitates adjustment of each set of hyper parameters.

\subsection{Data generation}
The wire data generation process consists of three main steps.

\subsubsection{Path generation}
We begin by randomly generating 1 to 10 wire paths in 3D space using Non-Uniform Rational B-Splines (NURBS). 
A threshold distance is enforced between the generated wires to prevent interpenetration. 
The wire paths are constrained to a z-axis range of 10 to 100 cm, with random noise introduced to increase variation. 

\subsubsection{Wire modeling and simulation setup}
\begin{figure}[b]
\centerline{\includegraphics[width=80mm]{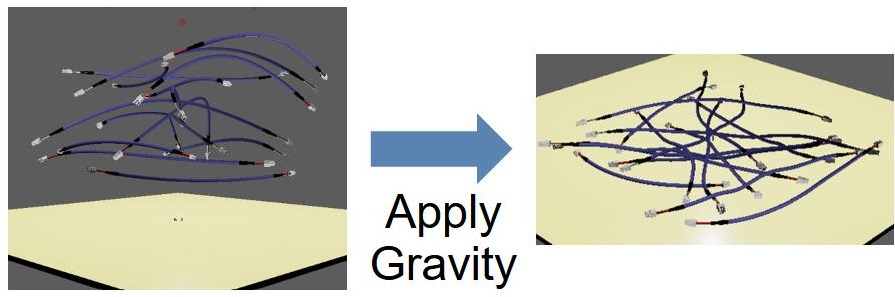}}
\caption{Simulation, before and after applying the gravity. The setup is composed of wire and connector, background, light source, and camera.}
\label{simulator}
\end{figure}

\begin{figure}[t]
\centerline{\includegraphics[width=90mm]{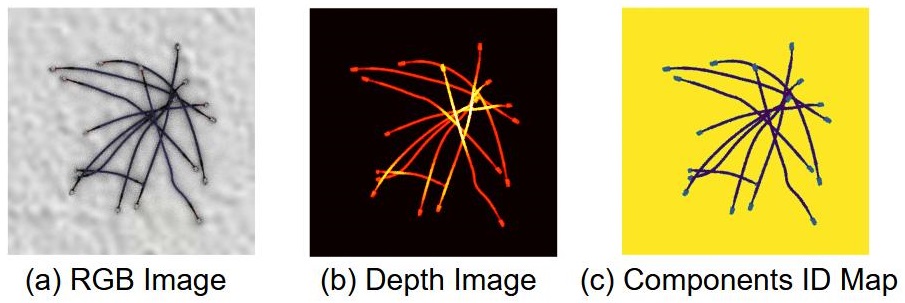}}
\caption{Raw outputs of the simulation, including the RGB image, depth image, and components ID map of the wire components.}
\label{sim_input}
\end{figure}

Next, we fit a wire model to the NURBS curves, incorporating soft-body characteristics and physical properties such as collision and friction. 
Additional components, such as connectors and picking regions, are also aligned with the NURBS curves. 
A hemispherical light source is employed to simulate natural lighting with minimal shadows, while the ground texture is randomized to achieve domain randomization. 
A top-view camera is positioned to capture images of the setup and the camera matrix used is also saved for subsequent calculations. 
The wires are initially suspended in the air. 
Gravity is then applied, causing the wires to fall, collide, and settle on the ground as shown in Figure \ref{simulator}.
Upon completion of this process, we render RGB images, depth maps, wire ID maps, components ID maps, picking region ID maps, and record the 3D positions of the stacked wires for 10 consecutive frames.
Figure \ref{sim_input} shows an example of RGB images, depth maps, and components ID maps. 

\subsubsection{Post processing}
\begin{figure}[t]
\centerline{\includegraphics[width=80mm]{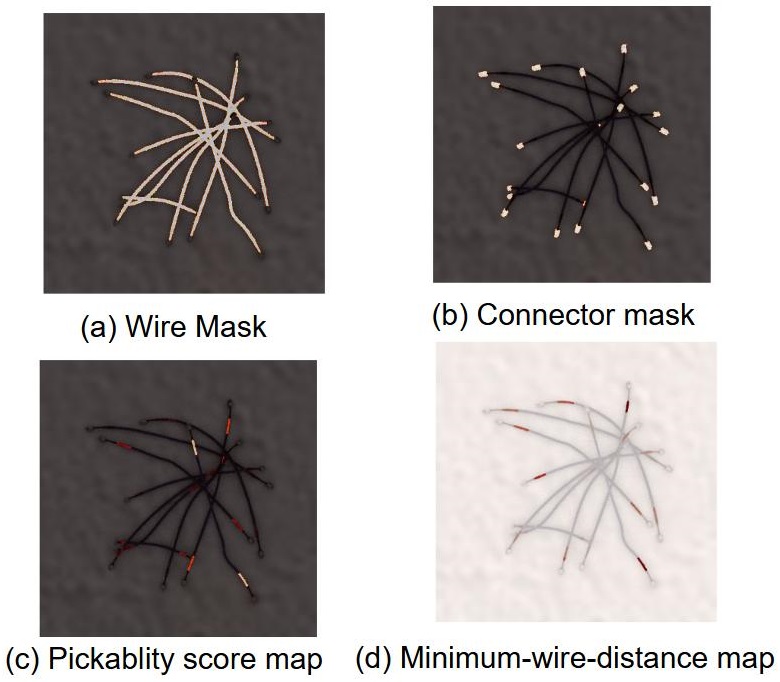}}
\caption{Post-processed results of the wire simulation data, including the wire mask, connector mask, angle map, pickability score map, and a minimum-wire-distance map overlayed on the rgb image.}
\label{sim_output}
\end{figure}

In the post processing phase, firstly, wire masks, connector masks, and picking masks are extracted from the respective ID maps. 
The wire ID map is utilized to calculate the layering of wires, where the bottom-most wires exhibit more pixel disconnections. 
The 3D wire positions, along with the camera matrix, are used to project the wires onto 2D curves on the images. 
A pickability score heatmap, and minimum distance to other wires map are then computed using the wire layers, 2D wire curves, and the picking area mask. 
In summary, our simulation approach allows us to render RGB-D images, wire and connector masks, and estimate pick-ability scores as shown in figure \ref{sim_output}.

In terms of performance, rendering a single data sample consisting of 10 frames takes approximately 45 seconds on an NVIDIA RTX 3050 Ti GPU, with an additional 25 seconds required for post processing. The total time varies depending on the number of wires and the computational power available.

\subsection{Grasp points detection}
\begin{figure}[ht]
\centerline{\includegraphics[width=80mm]{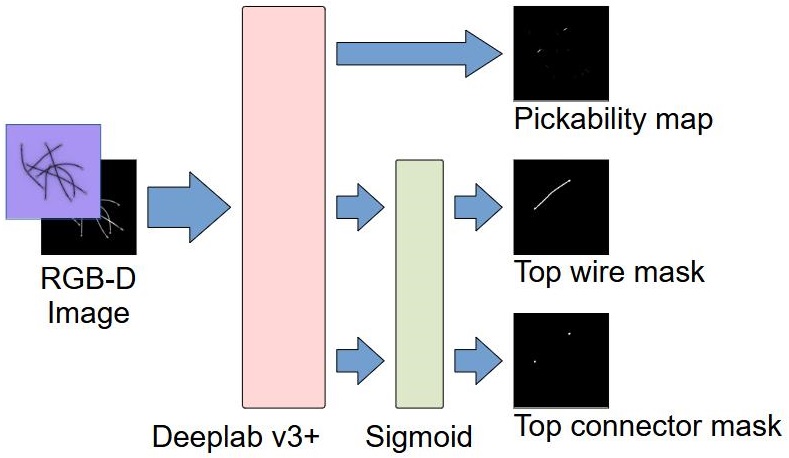}}
\caption{Overview of a model for grasp points detection.}
\label{model1}
\end{figure}

Figure \ref{model1} shows an overview of the model for grasp points detection.
The input of the model is RGB-D image.
The output of the model has three channels: a pickability score map, a best wire mask and a best connector mask.
The topmost wire with no other wires on top is referred to here as the best wire.
In the pickability score map, the grasping point of the best wire is 1, the grasping points of the other wires are 0.25 and the rest are 0.
In the top wire mask, only the best wire is set to 1 and the rest to 0.
In the top connector mask, only the best wire's connectors are set to 1 and the rest to 0.
It is the auxiliary task that outputs the best wire mask and the best connector mask.
We use Deeplab v3+\cite{b5} as the main part of the model.
Sigmoid function is applied to top wire mask and top connector mask.
Loss is calculated for each channel and then aggregated as in equation \ref{loss_calc}.
\begin{equation}
    Loss = \sum_k^3 w_k Loss_k
    \label{loss_calc}
\end{equation}
$Loss_k$ is the loss per channel and $w_k$ is the weight per channel.
MSE Loss is used for the pickability score map loss and Focal Tversky Loss\cite{b6} for the top wire mask and the top connector mask loss.

\subsection{Pose estimation}
\begin{figure}[t]
\centerline{\includegraphics[width=80mm]{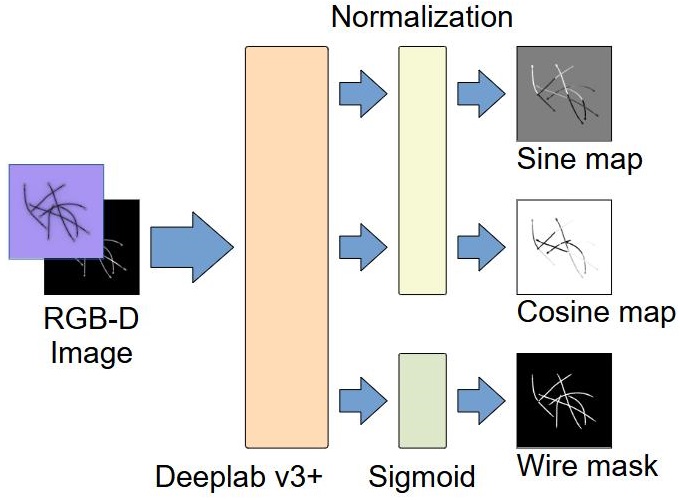}}
\caption{Overview of a model for pose estimation.}
\label{model2}
\end{figure}

\begin{figure}[ht]
\centerline{\includegraphics[width=60mm]{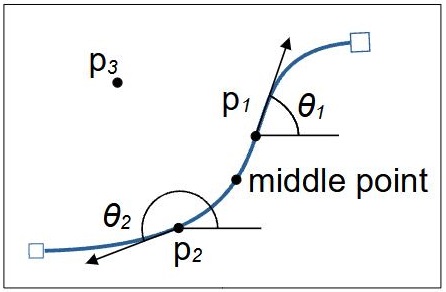}}
\caption{The method to determine $\theta$}
\label{calc_theta}
\end{figure}

Figure \ref{model2} shows an overview of the model for pose estimation.
The input of the model is RGB-D image.
The output of the model has three channels: a map of sine value, a map of cosine value, and a wire mask.
Values of heat maps are determined following steps below.
\begin{itemize}
    \item Determine the slope of the tangent line when the wire is a curve as $\theta$.
However, the direction of the curve is the direction of the nearest nearer connector from that point.
    \item Set $\theta$ of the background to 0.
    \item Calculate sin$\theta$ and cos$\theta$ at all pixels.
\end{itemize}
Examples are shown in Figure \ref{calc_theta}.
$\theta$ at $\rm{p}_1$ and $\rm{p}_2$ are $\theta_1$ and $\theta_2$, respectively.
$\theta$ at $\rm{p}_3$ is 0 because $\rm{p}_3$ is not on any wire.

In the wire mask, all the wire are set to 1 and the rest to 0.
It is the auxiliary task that outputs the wire mask.
Deeplab v3+\cite{b5} is used as the main part of the model.
Maps of sine and cosine value are normalized so that $\rm{sin}^2\theta + \rm{cos}^2\theta = 1$.
Loss is also calculated and summed for each channel.
MSE Loss is used for maps, and the sum of Dice Loss and Binary Cross-Entropy Loss for the wire mask.

\section{Mechanical design}
\subsection{Gripper of the main robot}
\begin{figure}[ht]
\centerline{\includegraphics[width=75mm]{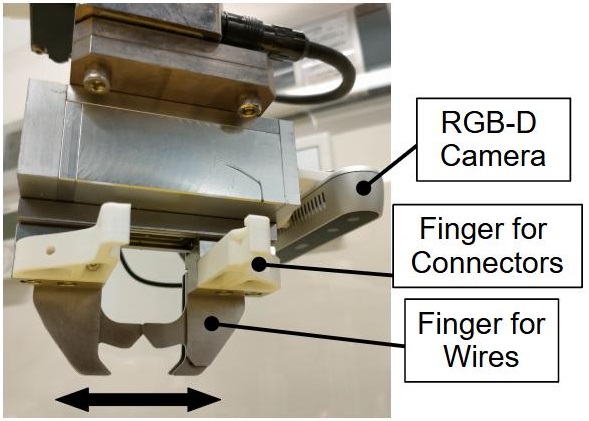}}
\caption{Overview of the gripper of the main robot.}
\label{main_gripper}
\end{figure}

The role of the main robot is to handle wires and insert connectors.
Figure \ref{main_gripper} shows the design of the gripper.
This gripper has two types of fingers, one for wires and one for connectors.
The two types of fingers are positioned so that they do not interfere with each other's movements.
Fingers for wires have returns and prevent grabbing more than one wire.

\subsection{Gripper of the second robot}
\begin{figure}[ht]
\centerline{\includegraphics[width=70mm]{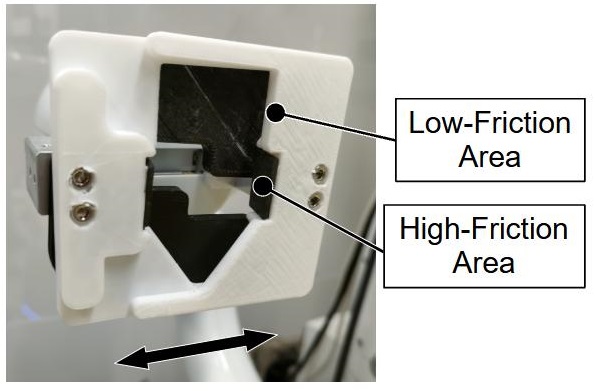}}
\caption{Overview of the gripper of the second robot.}
\label{second_gripper}
\end{figure}

The role of the second robot is to grasp and rotate the connector to achieve a defined connector posture.
Figure \ref{second_gripper} shows the design of the gripper.
The gripper fingers have areas of low friction and areas of high friction.
First, grip the connector with a low-friction area to facilitate detection of connector posture.
Then rotate the connector based on the detected posture and pass the connector to the main robot.
\section{Experiments}
\subsection{Model evaluation}
The created models were evaluated using simulations and real images.
\subsubsection{Simulation data}
500 simulated images were used to evaluate each model.
The results are shown in Table \ref{simexpres}.
\begin{table}[ht]
\caption{The result of model evaluation with simulation data.}
\centering
{\renewcommand\arraystretch{1.4}
\begin{tabular}{lcl}
\hline
                            & \multicolumn{2}{c}{Pose error (rad)}                      \\
Selecting the Best Wire     & \multicolumn{1}{l}{Mean} & Max                      \\ \hline
\multicolumn{1}{c}{496/500} & 0.10                     & \multicolumn{1}{c}{0.46} \\ \hline
\end{tabular}
}
\vspace{-3mm}
\label{simexpres}
\end{table}
First, we checked whether the grasping point obtained from the RGBD image was within the grasping range of the untangled wire.
In 496 out of 500 images, the grasping point was within the grasping range of the best wire.
The remaining four attempts all chose the wrong wire.
Second, the obtained angles were compared with the correct angles.
The mean difference in angles was 0.10 rad and the maximum was 0.46 rad which is considered small enough.
\subsubsection{Real data}
\begin{figure}[t]
\centerline{\includegraphics[width=85mm]{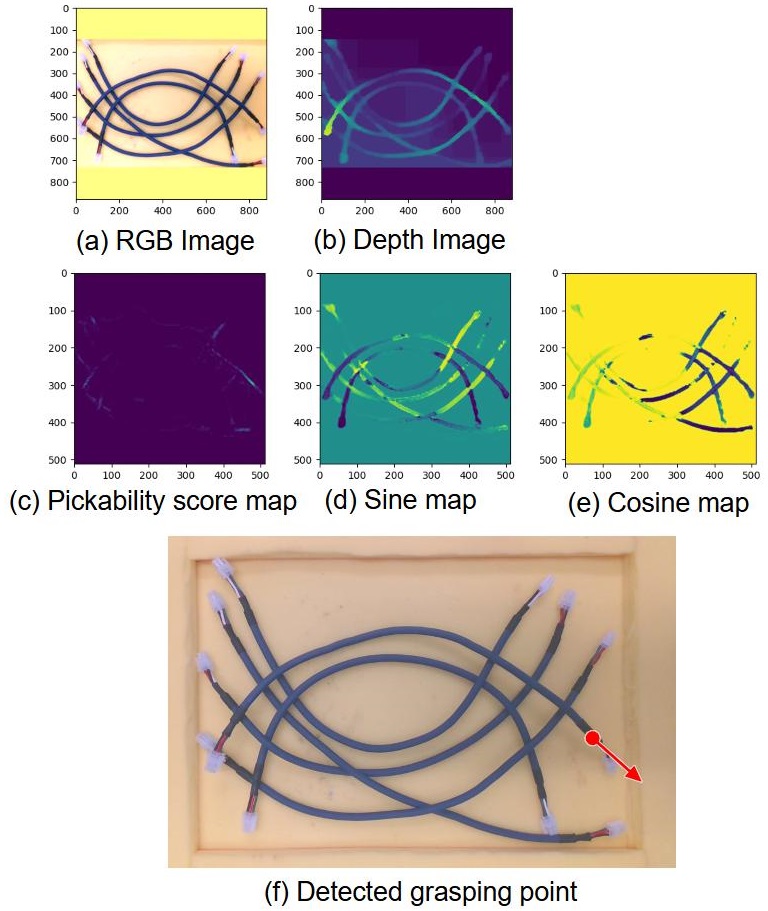}}
\caption{The result of grasping point recognition.}
\label{detection_result}
\end{figure}

We tried 50 times to find the grasping point and pose by taking real images.
An example is shown Figure \ref{detection_result}.
The results are shown in Table \ref{actualexpres}.
\begin{table}[t]
\caption{The result of model evaluation with real data.}
\centering
{\renewcommand\arraystretch{1.4}
\begin{tabular}{lll}
\hline
\multicolumn{2}{c}{Detect grasp point}                &                           \\
Any wire                  & Best wire                 & Detect correct posture    \\ \hline
\multicolumn{1}{c}{50/50} & \multicolumn{1}{c}{35/50} & \multicolumn{1}{c}{46/50} \\ \hline
\end{tabular}
}
\vspace{-5mm}
\label{actualexpres}
\end{table}
In all 50 cases, we were able to detect the part of a wire that could be grasped, and the best wire was selected 35 of the 50 times.
The number of times the angle deviated by more than $\pi/4$ rad was 4 times.
Through the trials with different configurations, we found that detecting the best wire for manipulation becomes challenging in scenarios where three or more wires converge at a single point or when the wires intersect in nearly parallel orientations.

\subsection{End to end setup}
\begin{figure}[ht]
\centerline{\includegraphics[width=90mm]{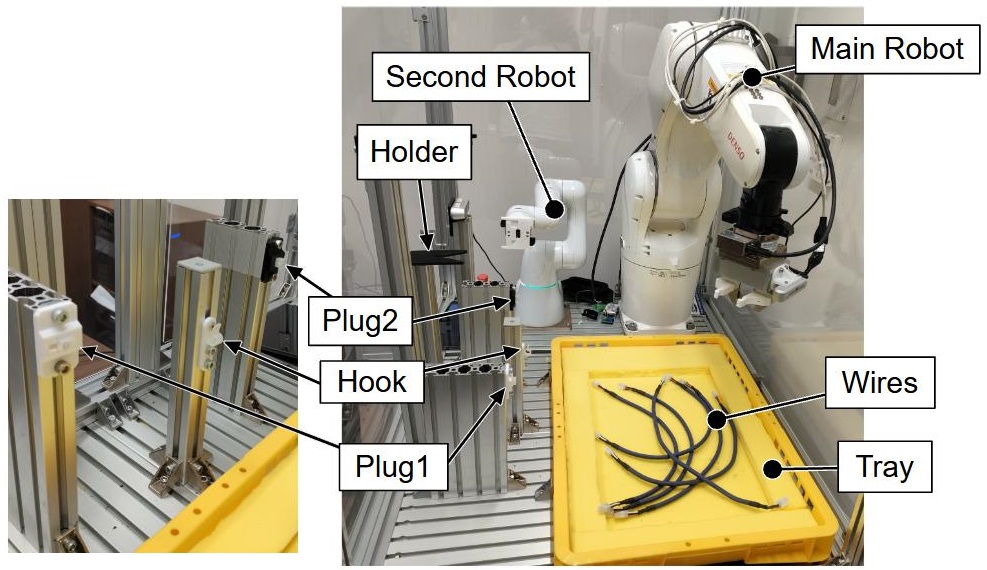}}
\caption{Overview of the entire setup.}
\label{setup_picture}
\end{figure}

We built the setup shown in Figure \ref{setup_picture} to evaluate that the developed robot can handle wires.
We used VS068 from DENSO as the main robot and Cobotta from DENSO as the second robot.
A holder is provided to ensure that the robot can securely grasp the wire near the connector.
The robot performs the following steps to assemble the wires.
\begin{enumerate}
    \item Detect grasping points of wires.
    \item Pick up a wire.
    \item Grasp the wire near the connector using the holder.
    \item Pass wire to the second robot and grasp a connector with the right posture.
    \item Insert the connector into the first plug.
    \item Hook the wire to the hook.
    \item  Pass wire to the second robot and grasp the other connector with the right posture.
    \item Insert the connector into the second plug.  
\end{enumerate}
The result of the actual assembly is shown in Figure 11-13.
\begin{figure}[t]
\centering
\begin{minipage}[t]{\columnwidth}
    \centering
    \centerline{\includegraphics[width=88mm]{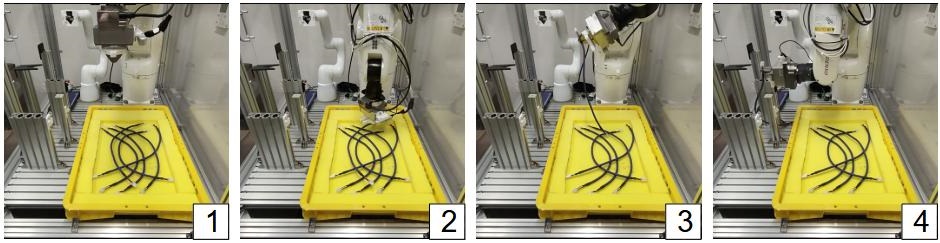}}
    \caption{The main robot picks up the wire. Then it moves the wire to the holder.}
    \vspace{5mm}
    \label{pickup}
\end{minipage}
\begin{minipage}[t]{\columnwidth}
    \centerline{\includegraphics[width=85mm]{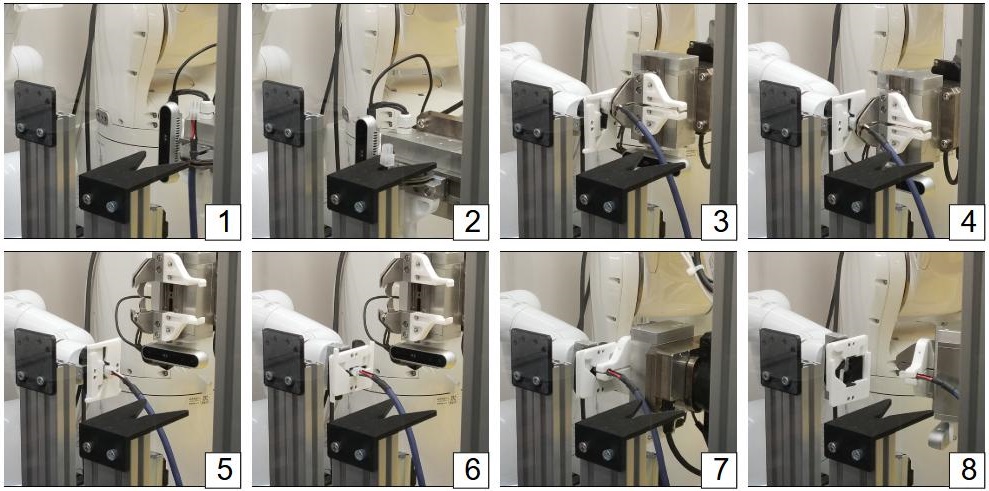}}
    \caption{The main robot cooperates with the second robot to grab the connector after grabbing the neck of the connector with the holder} 
    \label{regrip_connector}
    \vspace{5mm}
\end{minipage}
\begin{minipage}[t]{\columnwidth}
    \centerline{\includegraphics[width=85mm]{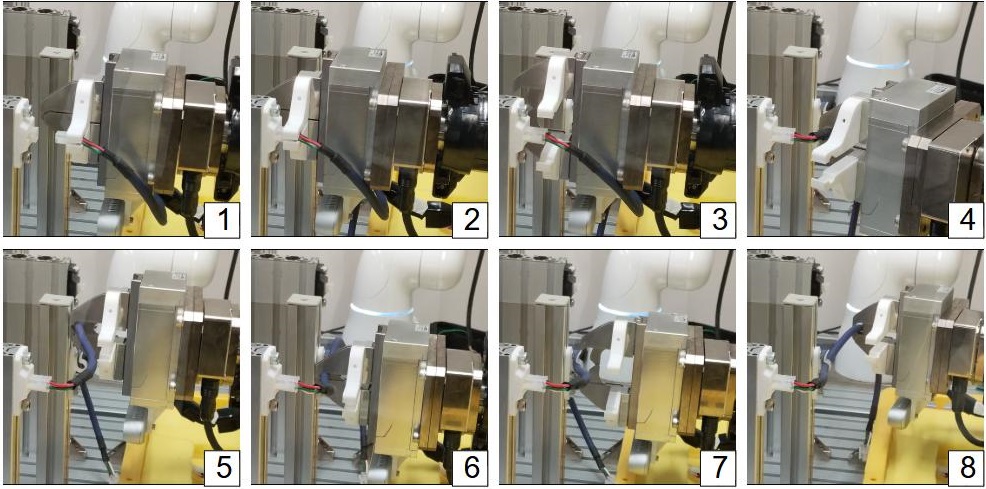}}
    \caption{The main robot inserts the connector into the plug and then hangs the wire on the hook.}
    \label{assembling}
\end{minipage}
\end{figure}




Ten attempts were made with six wires in place.
The results are shown in Table \ref{expres}.
\begin{table}[ht]
\caption{The result of wire assembly experiment}
{\renewcommand\arraystretch{1.4}
\begin{tabular}{lllll}
\cline{1-3}
Selecting the best wire  & Picking up a wire         & Completing assembly      &  &  \\ \cline{1-3}
\multicolumn{1}{c}{8/10} & \multicolumn{1}{c}{10/10} & \multicolumn{1}{c}{7/10} &  &  \\ \cline{1-3}
                         &                           &                          &  &  \\
                         &                           &                          &  & 
\end{tabular}
}
\label{expres}
\vspace{-10mm}
\end{table}

The entire assembly took 2 minutes and 11 seconds.
Although the robot was able to pick the best wire 8 times, we were able to pick a wire on all attempts.
In assembly, there were two failures in passing from the main robot to the second robot and a failure in hooking.
This is due to the fact that there is no mechanism to detect failures and retry.
As a future improvement, we will use more sensors for these operations to improve the success rate.

\section{Conclusion and Future Work}
We developed a robot that can manipulate wires skillfully.
The robot can detect untangled wires using machine learning models with the use of a dataset generated by a simulator.
By employing a gripper with two distinct fingers and the collaboration of two robots, we successfully performed a sequence of tasks including picking up the wire, inserting it into the plug, and hanging it on the hook.
While the robot demonstrated proficiency in handling untangled wires, it faced challenges with closely packed wires.
Addressing these limitations will require enhancements in both the machine learning algorithms and the mechanical design of the gripper.
Future work will focus on integrating multi-view images into the learning process to improve the accuracy and robustness of wire detection and manipulation. 
By incorporating data from multiple perspectives, the system could develop a more comprehensive understanding of the wire configurations, potentially enhancing its ability to handle more challenging scenarios.

\end{document}